# Can large language models assess how well behaviour change techniques are delivered? Proof-of-concept study of exercise coaching transcripts

Felix Jozsa[1], Julia Ive[1], Chloe McPherson[2], Sophie Reale [3] Paulina Schenk [1], Costafreda Gonzalez S [1], Liz Steed[2]

1 University College London, London, United Kingdom
2 Wolfson Institute of Population Health, Queen Mary University of London, London, United Kingdom
3 Allied Health Professionals, College of Health, Wellbeing & Life Sciences, Sheffield Hallam University, Sheffield, UK
4. North London NHS Foundation Trust

Corresponding Author
Dr Liz Steed
Reader in Health Psychology
Yvonne Carter Building
58 Turner Street
Queen Mary University of London
E1 2AB

Abstract

Background: Assessing whether behaviour change interventions are delivered as intended is essential for interpreting study results that evaluate their effects. Current gold-standard assessment requires manual coding of recorded sessions by trained human raters, incurring significant time cost. Large language models (LLMs) have the potential to make fidelity assessment automated and scalable, but their reliability in this domain has yet to be formally evaluated.

Objective: To develop and evaluate a proof-of-concept pipeline using locally hosted LLMs to score delivery of behaviour change techniques (BCTs), and the communication styles used to deliver them, in line with the Behaviour Change Intervention Ontology, and to explore stakeholder views on this use of artificial intelligence (AI).

Methods: We analysed 10 transcribed induction sessions between men with prostate cancer and exercise professionals from the STAMINA trial. Four BCTs (consider pros and cons, goal strategizing, instruct how to perform the behaviour, and self-monitor behaviour) were scored for quality of delivery, alongside linked communication styles and a global warm/aloof rating. Two open-weight LLMs (DeepSeek-R1-Distill-Llama-8B and Qwen2-7B-Instruct) were run within a Trusted Research Environment. Each technique was scored against the full transcript at several sampling temperatures, combined by majority vote. Every positive score required a verbatim quotation, checked automatically against the transcript, with re-prompting when no exact match was found. The pipeline was developed iteratively on 5 transcripts, then fixed and applied once to 5 held-out transcripts. Scores were compared with ratings from two trained members of the team. In parallel, discussion groups with academic fidelity researchers (n=8) and people with lived experience of health conditions (n=28) were run to assess concerns and expectations when considering this use of AI.Results: On held-out transcripts, final agreement with the human gold standard for BCT delivery was 74% (14/19; DeepSeek) and 90% (18/20; Qwen), versus 75% (15/20) between human raters. For communication styles, agreement was 89% (49/55) and 98% (54/55), versus 93% (51/55). First-attempt quotations were verbatim 96.0% (870/906) of the time; all 36 non-verbatim quotations (18 fabricated) were corrected on re-prompting, so every positive consensus score (69/69) rested on verified evidence. By requiring unanimity, rather than majority consensus, among LLMs in a group, it is possible to increase fidelity to human gold-standard; however, this increases the number of scores flagged for human review when no unanimous decision is reached by the model group. Thus, there is a trade-off between model accuracy and human workload reduction. Stakeholders were cautiously optimistic but stressed data governance, the limits of AI in interpreting subtle communication, and the need for continued human oversight.

Conclusions: Locally hosted LLMs can score BCT delivery and communication style in real-world behaviour change transcripts at a level comparable to agreement between trained human raters, with every score traceable to verified quotations. Larger samples, including with patients with varied backgrounds and communication styles, additional BCTs and other target behaviours are needed before considering clinical deployment.

## Background

Artificial Intelligence is showing huge potential in many fields of medical research from areas as diverse as diagnostics and prognostics [1-4], to supporting surgeons in operations [5,6] and to helping develop interventions to change behaviour [7]. Further it has shown potential in developing research methods. Recently AI has been used to support ontological coding within systematic reviews [8,9], deductive coding of qualitative data [10] as well as attempts for use in inductive qualitative data analysis [11]. Whilst there is ongoing debate around whether AI and specifically Large Language Models (LLMs) should have a role in reflexive analysis of qualitative data [12] there clearly is potential for them to do so [13]. A methodology where AI and particularly LLMs have strong potential is in deductive coding of treatment fidelity in intervention delivery [14].

Fidelity is essentially whether an intervention is delivered and received as planned [15]. Understanding this is essential within clinical trials to be able to detect low fidelity as a source of type 2 errors when null results occur and thus ensure trial interpretation is accurate [16]. Fidelity is particularly important in psychological or behavioural interventions where delivery is not as simple as comparing one medication versus a placebo. The importance and interest in assessing fidelity is reflected in the number of publications defining it [17], guidelines for process evaluations recommending measuring it [18] as well as recently published reporting guidelines for fidelity assessment itself [19].

Two major challenges face the researcher who wants to assess fidelity of behaviour change interventions i) the heterogeneity in interventions, and inconsistent reporting around the design, techniques used or person delivering interventions and ii) inconsistent fidelity tools and the amount of time and training required to assess fidelity reliably.

To address heterogeneity in intervention description the Human Behaviour Change Project was initiated [8]. This project has developed an advanced ontology (i.e. a computer-readable classification system) the Behaviour Change Intervention Ontology (BCIO) to support the consistent planning and description of behaviour change interventions [20-22]. This broad ontology includes lower-level ontologies for behaviour change techniques (BCTs), mode of delivery, style of delivery, mechanisms of action and intervention contexts and outcomes [23-25]. There is increasing evidence of researchers using the BCIO to code interventions in behavioural science [26-28].

Resources to conduct gold standard fidelity coding are high as they require recording many intervention sessions, using either audio or video methods, and manual coding by a minimum of two researchers. For most research projects only a small sample of data is ever feasible to assess. In addition, human coding is itself imperfect. In transcripts of smoking-cessation support, trained coders agreed on 81-87% of BCT codes [29]. Judging how well a technique is delivered, rather than just whether it occurred, is harder still: a scale rating the quality of goal setting in 85 transcribed sessions reached kappa 0.68 [30]. The task grows in complexity as frameworks expand: the BCIO now defines 306 techniques (at the time of this paper’s publication). Coding at that scale is challenging and potentially not realistic for human coders within timelines. It does however suit LLMs, which can assess each technique separately, consistently and at low cost.

This study therefore aimed to develop a ‘proof of concept’ LLM to code BCTs delivered in a behavioural lifestyle intervention [31] as an exemplar, before further progression, development and testing in line with the BCIO.

### *Prior work*

Using LLMs to assess intervention delivery is an emerging area [32,33], with work so far mainly being in the field of clinical psychology [14,34] and specifically in the assessment of motivational interviewing (MI) delivery, a counselling approach which aims to resolve people’s ambivalence about behaviour change. Standardised assessment schemas in the form of the Motivational Interviewing Skill Code (MISC) [35], which codes counsellor and client language, and the Motivational Interviewing Treatment Integrity code (MITI) [36] which combines global ratings with counts of counsellor behaviours, may have facilitated this. Early studies have used statistical text classification and other natural language processing methods, with performance varying across behavioural codes and levels of aggregation [37–39].

More recently, Ali et al. [40] developed AutoMISC, an LLM-based system that segments MI transcripts into individual utterances and assigns hierarchical MISC codes. Its best-performing configuration used three preceding speaker turns as context. Accuracy reached 82% for broad counsellor codes and 88% for broad client codes. Aggregated utterance codes predicted overall session quality, while changes in client change/sustain talk across a session correlated with changes in confidence in quitting smoking one week later. Mahmood et al. [41] applied automated MISC coding to evaluate a fully generative MI chatbot for smokers. Both studies assessed specific conversational behaviours and used their distribution across sessions to characterise MI delivery.

These findings suggest that LLMs may assist human coders in identifying intervention delivery. Automated identification of BCTs has so far only focused on evidence synthesis from evaluation reports rather than evaluation of intervention delivery [8,9]. These reports were annotated using the BCIO, and the extracted features were used to develop an extraction system and a prediction tool that predicted trial outcomes for novel scenarios [42]. This work showed that BCTs can be identified automatically from written descriptions of interventions. It did not, however, assess whether techniques were actually delivered in practice, which requires analysing what intervention deliverers say during sessions.

## Study aims

This study asked whether LLMs could be used to assess the fidelity of BCT delivery in real-world behaviour change sessions. Our first aim was to iteratively develop an AI algorithm able to code up to four BCTs in line with the BCIO. Our second aim was to conduct a blinded evaluation comparing the reliability of the developed algorithm with coding conducted by two trained human fidelity assessors. Finally, we held Patient and Public Involvement (PPI) and stakeholder discussions to explore whether this is an acceptable use of LLMs and to inform the next steps in research development.

# Methods

The study involved retrospective analysis of a data corpus collected from a lifestyle behaviour change intervention [STAMINA NIHR RP-PG-1016-20007 [31]. Ethical approval for the original collection of data was provided by West of Scotland Research Ethics Committee (120/WS/0069) and included informed consent for data to be used in fidelity assessments. Chief investigator and sponsor approval for this extended use of data was obtained. Further ethical approval for the proposed specific use of the data was acquired from Queen Mary University of London ethics board (QME25.1756). All data was held securely within UCL's ARC Trusted Research Environment. The Artificial Intelligence (including LLMs) hosted in this environment did not use any external application profiling interface (API).

## Data Corpus

The raw data consisted of ten deidentified transcribed initial intervention ‘induction’ sessions, held between men with prostate cancer (participants) and an exercise professional (STAMINA trained personal trainer) as part of the STAMINA study [31] The ten sessions included ten different participants and seven different exercise professionals and were randomly selected from a total of 389 delivered induction sessions. Full details of the intervention and results of the STAMINA trial are available [31,43].

All transcripts were ‘induction’ sessions of approximately 20-30 minutes where men were introduced to the idea of exercising. The objective of the session was to identify initial attitude to exercise, prior exercise experience and current worries or concerns. Exercise professionals (EPs) underwent two levels of training – Level 1 included three self-directed online modules and Level 2 was one full day face to face training. EPs were supported in delivery by a manual and monthly ‘drop in’ sessions with the research team designed to rapidly respond to queries. Full details on the exercise professional intervention is available [43] and described in Appendix 1a. The planned BCTs to be delivered in the induction session, using BCIO definitions are shown in table 1. In all instances the BCT was related to exercise behaviour.

Table 1: Definitions according to BCIO

| | Grouping | BCT | Definition |
| --- | --- | --- | --- |
| BCT Ontology | | | |
| BCIO:007008 | Goal directed BCT | Goal strategizing BCT | A <goal directed BCT> in which the person analyses factors influencing the behaviour and generates, selects, or reviews strategies to increase facilitators and overcome barriers. |
| BCIO:007024 | Monitoring BCT | Self-monitor behaviour BCT | A <monitoring BCT> in which the person uses a method to monitor and record their behaviour |
| BCIO:007050 | Guide how to perform behaviour | Instruct how to perform a behaviour BCT | A <guide how to perform behaviour BCT> that involves telling the person how to perform the behaviour. |
| BCIO:007069 | Increase awareness of consequences BCT | Consider pros and cons BCT | An <increase awareness of consequences BCT> that advises identification and comparison of the positive and negative consequences of performing or not performing the behaviour. |
| Style Ontology | Communication Style (CS) | | |
| BCIO:044123 | | Warm CS | A communication style which demonstrates human interest and caring. |
| BCIO:044081 | | Aloof CS | A communication style characterised by a lack of empathy or compassion for the recipient. |
| BCIO:044079 | | Active participation encouraging CS | A communication style marked by fostering the involvement of the recipient as an engaged actor in the activity to be undertaken rather than as a passive recipient. |
| BCIO:050389 | | Direct CS | A communication style characterised by the explicit presentation of information. |
| BCIO:044122 | | Verbally dominant CS | A communication style characterised by one participant having more control over a conversation than the other. |

The first transcript was used as training material for both human coders and to develop initial prompts for the algorithm. In total five transcripts (including the training transcript) were used to iteratively develop the algorithm (development set) and five further transcripts (held-out set) were used in the final blind testing of the algorithm relative to human coding. See table 2 for statistics on words and EP and participant utterances.

**Table 2. Transcript characteristics by set.** Summary values for the development and held-out transcript sets.

| Characteristic | Development (n = 5) | Held-out (n = 5) | All transcripts (n = 10) |
| --- | --- | --- | --- |
| ***Transcript length*** | | | |
| Length (words), mean (SD) | 1,582 (639) | 2,964 (2180) | 2,273 (1681) |
| Total utterances, mean (SD) | 109.4 (40.6) | 136.6 (89.3) | 123.0 (66.9) |
| Coach utterances, mean (SD) | 55.2 (20.3) | 68.6 (44.7) | 61.9 (33.5) |
| Patient utterances, mean (SD) | 38.4 (26.1) | 67.2 (44.0) | 52.8 (37.3) |
| Words per coach utterance, mean (SD) | 19.1 (5.1) | 29.8 (10.6) | 24.4 (9.7) |
| Words per patient utterance, mean (SD) | 8.5 (2.0) | 13.7 (7.1) | 11.4 (5.8) |

## Human Fidelity Coding

The fidelity coding protocol used in STAMINA was based on the original Behaviour Change Taxonomy v1 [44] and incorporated the MITI to assess communication. In this study in order to align with the BCIO we used BCIO definitions as described in table 1 and omitted the MITI. We recoded all transcripts and coded quality of BCT delivery on a three point scale of 0= not delivered but applicable, 1 = delivered partially, 2= delivered in full. For two BCTs which had two elements (‘goal strategizing BCT –i) problems and ii)solutions and ‘consider pros and cons BCT' i) pros and ii) cons) a four point scale was used 0- not delivered, 1= only one element delivered, 2= both elements delivered but only partially, 3= both elements delivered fully. We also coded communication style for each BCT (1= present, 0= absent) in line with the BCIO style ontology [25]. We coded global conversation as Warm or Aloof and individual BCTs on BCIO:044079 active participation encouraging (desired for goal strategizing BCT and consider pros and cons BCT) and BCIO:050389 direct communication (desired for self-monitor BCT and instruct how to perform behaviour BCT). See appendix file 1b for full details of final coding protocol. We were only interested in the presence, quality and communication style of BCT delivery not how many times it was delivered.

Human coding of all transcripts was by two health psychologists (LS and CM). LS has extensive experience of coding BCTs having conducted similar work and was part of the original team assessing fidelity for the STAMINA programme. CM was new to coding and underwent online behaviour change taxonomy training with mentoring from LS. Coding was in accordance with the definitions of BCTs given in the BCIO (revision #3 13 Feb’24). The first transcript was used by both coders to jointly identify what BCTs and communication styles were present, including highlighting text which was felt indicative of a BCT. Where there was disagreement between coders on quality of BCT delivery, review of sections of the highlighted text took place and was discussed until agreement was reached. Where such discussion led to refined understanding in either BCT communication or quality this was fed back to the AI team so it could be integrated in the AI algorithm. Four further transcripts were used to optimise blind coding between human coders by discussing discrepancies and agreeing a consistent approach to coding. This training was done alongside development of the LLM algorithm. When no further refinements were deemed necessary the scoring system was agreed as final and used in reliability coding (see Appendix 7 for the final BCT scoring prompts and criteria, version 9).

## Developing the algorithm

The function of the algorithm was initially agreed between behavioural and computer scientist colleagues. BCT understanding and quality criteria refined during joint coding of the first transcript were translated into an initial set of LLM prompts. An iterative process of developing prompts, reviewing output and prompt refinement was conducted through weekly meetings with the study team thus ensuring human in the loop at every stage of development.

**Model selection.** We first compared four open-weight large language models (LLMs) that can be hosted locally: DeepSeek-R1-Distill-Llama-8B (DeepSeek, [45]), Qwen2-7B-Instruct [46], Phi-4-mini-flash-reasoning [47] and Gemma-4-E4B-it [48] see (Appendix 2 for Hugging face cards). An LLM’s “temperature” setting controls how predictable its answers are. At 0, the model always gives its most likely answer; higher values allow more varied answers. In an initial comparison on the development transcripts at temperature 0, DeepSeek and Qwen performed best, so both were used in all later work.

**Model input**. For every scoring criterion, the model received the full transcript. Each BCT was scored in a separate request, which contained that BCT’s scoring instructions and the complete transcript. The full transcript was also used to rate how each BCT was delivered (its communication style), and to make the global judgement of whether the session was Warm or Aloof. The only exception was length. A transcript longer than 2,000 words was divided into two consecutive halves at a natural break between speakers. Each half was then scored separately against the same instructions, and the results were combined (see below).

In developing the algorithm, we initially considered providing the model with a window of consecutive exchanges to assess BCT delivery and communication style. However, a single BCT could be delivered across several parts of the conversation, the same utterance could contribute to more than one BCT, and the practitioner’s communication style could vary over the course of the session. Taking these factors into account, we then decided to provide the transcript in its entirety.

**Scoring and consensus**. The same model can give different answers when asked the same question twice. To account for this, each transcript was scored multiple times, once at each of a range of chosen temperatures. The final pipeline combined three runs per transcript at temperatures 0.0, 0.2 and 0.4. This combination performed best on the development set, and it was then evaluated once on the held-out transcripts (see Appendix 4 for details).

In each run the model gave, for each technique, a score, a short explanation, and quotations copied word for word from the transcript to support the score. It then judged the communication styles. If a technique scored 0, its styles were automatically marked absent, because there was no relevant coach speech to judge. When a transcript had been split, the higher of the two halves’ quality scores was kept, because a technique is usually delivered fully in one place and only mentioned briefly elsewhere. A style counted as present if it appeared in either half. The final score for each item was decided by majority vote: a score was accepted only if at least three of the five runs agreed on it. If no score reached a majority, the item was passed to a human to decide.

**Evidence verification**. LLMs sometimes “hallucinate”, producing text that sounds plausible but is not in the source. To guard against this, every quotation the model gave was checked automatically against the full transcript. Small differences in capital letters, punctuation and spacing were ignored, but the wording had to match exactly. Lines in which the model explained its own reasoning, rather than quoting, were excluded from this check. Each quotation was then sorted into one of three groups:

- verified: it appears in the transcript;
- near-miss: it is not an exact match, but it matches at least 90% of a line in the transcript, which shows it comes from the right passage but was reworded or copied imperfectly;
- fabricated: it does not appear in the transcript at all (less than 90% match).

If a score above 0 had no verified quotation, the model was asked up to two more times at temperature 0, either to give an exact quotation or to lower its score to a level it could support. If the score still had no verified quotation, it was kept but labelled unevidenced. It still counted in the majority vote but was reported separately in the evaluation (see Appendix 3 for full details).

The quotation results were then combined into a hallucination check for each technique, with four possible outcomes:

- Pass – all quotations are verified.
- Pass (near-miss) – some quotations are near-misses, but none were fabricated.
- Fail (fabricated) – at least one quotation is fabricated.
- Fail (unevidenced) – a score above 0 has no verified quotation in any run, even after follow-up requests.

We also tracked the evidence rate: the proportion of scores above 0 that were backed by at least one exact quotation. A rate that stayed below 80% was taken to indicate a systematic quoting problem rather than chance.

**Second-model audit.** A different LLM then reviewed each agreed delivery score, acting as a second marker (for example, DeepSeek was used as a second model, when Qwen was used as the first model). Like the first model, it was given the full transcript, together with the scoring instructions, the agreed score and the quotations used to support it. It could keep, lower or raise the score, but any change had to be backed by its own exact quotation from the transcript. Its quotations were checked in the same way as the first model’s. If the reviewing model changed a score and supported the change with an exact quotation, its score was used.

## Evaluation

**Hallucination checks**. For each model we recorded how often each hallucination-check outcome occurred (Pass, Pass (near-miss), Fail (fabricated) and Fail (unevidenced)), together with the evidence rate.

To show how much the follow-up requests helped, we also examined the model’s first attempts at quoting. For each first quotation that was not verified, we recorded whether a follow-up request fixed it, whether it made no difference because the same score was already supported by another verified quotation, or whether it was never fixed.

**Agreement with human experts.** The final scores were compared with scores from the two human raters. A model score counted as correct if it matched at least one of the two raters. The experts sometimes disagreed with each other, and in those cases both answers could be reasonable. We calculated agreement both before and after removing scores that lacked supporting quotations, and we recorded how many items were removed. For every score the reviewing model changed, we recorded whether the change moved the score closer to the human ratings, or further from them. Agreement between the human raters was measured as exact (unanimous) agreement.

## Eliciting stakeholder and Patient and Public Involvement (PPI) perspectives

To understand stakeholder perspective’s (e.g. value of this research, worries, concerns, perceived benefits) on the development of an AI fidelity tool we held discussion groups with two stakeholder groups i) academics with knowledge of fidelity assessment and intervention design in behavioural science; ii) people with lived experience of health conditions and potential recipients of behaviour change interventions (PPI). The aim was to guide whether to take the research forward and consider issues that would be important in future research.

i) Academic Stakeholders

Discussion group participants were purposively invited from the study teams’ network and aimed to ensure participation reflected ranging experience in fidelity methods (both design and application) and academic versus corporate intervention designers. Potential participants were informed prior to the session the topic of the meeting and assured that all viewpoints were welcomed. The session began with a brief presentation of the completed research and ideas for next steps, free flowing conversation was encouraged to elicit as broad reflections as possible. The session was conducted using MS Teams and participant consent to record the session was obtained. All participants were assured of anonymity in reporting.

ii) Lived experience (PPI) participants

The study was advertised within the Wolfson Institute of Population Health, QMUL PPI newsletter. This is sent out monthly to a network of individuals at their request. Anyone interested in this project, were invited to contact the research assistant for further details. The network has specifically been designed to be diverse in terms of both illness experience, ethnicity, age etc. Participants were instructed that they would need to sign a consent form to agree to recording of the session which was to be conducted over MS Teams. All participants were eligible for a £30 voucher as an acknowledgement of their time. No demographic or clinical data was sought from participants as this was not deemed critical to the topic of discussion and unnecessary barriers wanted to be avoided.

Analysis of all discussion groups was by listening back to recordings and noting down key discussion points. This was also supported by co-pilot. Groupings were then compared between groups and a summary made of consistent themes or areas of discussion. This comparison and summary work did not use co-pilot or any other AI.

# Results

The human coding (see table 3) showed that there was some difference in the quality of delivery of different BCTs. 'Instruct how to perform the behaviour' was consistently fully delivered whist 'self-monitor behaviour' was more poorly delivered. Communication style typically was active participation encouraging and warm and there were few incidences of verbally dominant or aloof styles. For each BCT or communication style only one incidence per transcript was coded so there were a total of 5 ratings for each set of five transcripts.

**Table 3. Scored items and human scores by transcript set.**

| Assessment | Item | Scale | Development (n = 5) | Held-out (n = 5) | All transcripts (n = 10) |
|---|---|---|---|---|---|
| ***BCT delivery, mean (SD)*** | | | | | |
| BCT delivery | Consider pros and cons | 0–3 | 1.90 (1.52) | 2.90 (0.22) | 2.40 (1.15) |
| | Goal strategizing | 0–3 | 2.60 (0.55) | 2.80 (0.27) | 2.70 (0.42) |
| | Instruct how to perform the behaviour | 0–2 | 2.00 (0.00) | 2.00 (0.00) | 2.00 (0.00) |
| | Self-monitor behaviour | 0–2 | 0.70 (0.84) | 0.40 (0.65) | 0.55 (0.72) |
| | **Delivery total: BCTs delivered (score > 0), n/N (%)** | | **17/20 (85%)** | **17/20 (85%)** | **34/40 (85%)** |
| ***Communication styles present, n/N (%)*** | | | | | |
| Consider pros and cons | Active participation encouraging | 0/1 | 4/5 (80%) | 5/5 (100%) | 9/10 (90%) |
| | Verbally dominant | 0/1 | 1/5 (20%) | 0/5 (0%) | 1/10 (10%) |
| Goal strategizing | Active participation encouraging | 0/1 | 5/5 (100%) | 5/5 (100%) | 10/10 (100%) |
| | Verbally dominant | 0/1 | 0/5 (0%) | 1/5 (20%) | 1/10 (10%) |
| Instruct how to perform the behaviour | Active participation encouraging | 0/1 | 5/5 (100%) | 5/5 (100%) | 10/10 (100%) |
| | Direct | 0/1 | 5/5 (100%) | 5/5 (100%) | 10/10 (100%) |
| Self monitor behaviour | Active participation encouraging | 0/1 | 2/5 (40%) | 2/5 (40%) | 4/10 (40%) |
| | Direct | 0/1 | 3/5 (60%) | 1/5 (20%) | 4/10 (40%) |
| | Verbally dominant | 0/1 | 1/5 (20%) | 0/5 (0%) | 1/10 (10%) |
| Global | Warm | 0/1 | 5/5 (100%) | 5/5 (100%) | 10/10 (100%) |
| | Aloof | 0/1 | 0/5 (0%) | 0/5 (0%) | 0/10 (0%) |
| | **Styles total: styles present, n/N (%)** | | **31/55 (56%)** | **29/55 (53%)** | **60/110 (55%)** |

The final scoring pipeline that was used by our LLM is shown in Figure 1. Details of earlier versions of our pipeline are described in Appendix 4 as are methods that were tried and subsequently excluded (i.e. second audit model). To optimise accuracy of coding by the LLM the following instructions were provided:

The final algorithm was directed to perform the following actions:-

i) Algorithm to identify all parts of text related to behaviour of interest (in this case exercise defined as both supervised and unsupervised)

ii) To code quality of BCT delivery across the whole transcript, and to give the passages of text used to support each score

iii) To code each BCT and then code for communication style

iv) To take transcript as a whole and code overall communication style

v) To give a justification for each score, with confidence shown by how far independent runs agree (for example, when majority of runs give the same score) and by how widely their scores vary

vi) To run the coding several times with one LLM at different temperatures, each run giving BCT scores and quotations

vii) To accept a score above 0 only with a verbatim quotation, re-prompting at temperature 0 and otherwise marking it unevidenced

viii) To settle each item’s score by majority vote across runs

ix) To flag items with no majority, or with no verified quotation, for human review

Figure 1 **– How the pipeline scores a transcript.**
*Each counselling transcript stays inside the Trusted Research Environment and is scored several times by a single language model, each time at a different sampling temperature (also see Appendix 5). Every run gives a score for each behaviour-change technique, backed by a quotation from the transcript. A checker compares each quotation against the transcript, word for word; a score only counts if its quotation matches, and if it doesn’t, the model gets up to two more tries at temperature 0. Once the runs are in, their scores are combined by majority vote: when most runs agree, that score is accepted automatically, and when they do not, the item goes to a human reviewer. Finally, the accepted scores are checked against existing human gold-standard scores to see how closely the two agree.*

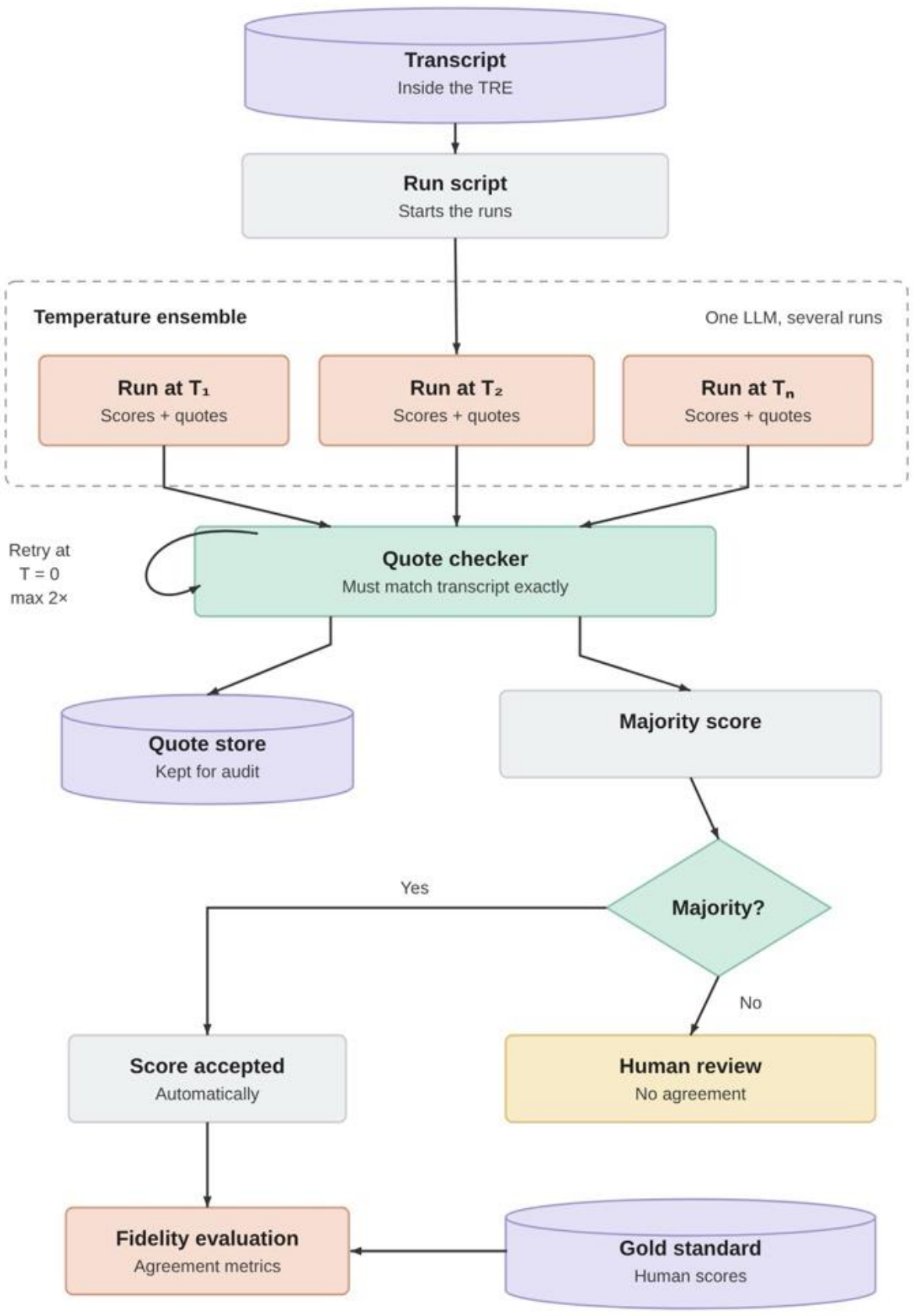

After development, the final pipeline (Figure 1) was fixed and applied without further changes to the five held-out transcripts. Each transcript was scored by DeepSeek and Qwen separately. The resulting consensus scores were compared with the human gold standard, and every quotation offered as evidence was audited against the transcript.

## Final algorithm reliability

For BCT delivery (Table 4), DeepSeek agreed with the human gold standard on 95% (18/19) of development items and 74% (14/19) of held-out items. Qwen showed the opposite pattern: 75% (15/20) on the development set and 90% (18/20) on the held-out set. For comparison, the two human raters agreed with each other on 85% (17/20) and 75% (15/20) of items respectively.

***Table 4. Final pipeline performance on BCT delivery and communication styles.*** *Agreement with the human gold standard (the proportion of items matching at least one of the two raters) for each model, shown alongside agreement between the two human raters, on the development and held-out transcript sets. Each set had 20 delivery items and 55 style items. DeepSeek reached no majority on one delivery item per set, flagged for human review and excluded from its denominator; Qwen reached a majority on every item.*

| Assessment | Transcript set | DeepSeek | Qwen | Human–human agreement |
| --- | --- | --- | --- | --- |
| BCT delivery | Development | 95% (18/19) | 75% (15/20) | 85% (17/20) |
| | Held-out | 74% (14/19) | 90% (18/20) | 75% (15/20) |
| Communication styles | Development | 96% (53/55) | 96% (53/55) | 87% (48/55) |
| | Held-out | 89% (49/55) | 98% (54/55) | 93% (51/55) |

Agreement was higher for communication styles. Both models agreed with the gold standard on 96% (53/55) of development items. On the held-out set, DeepSeek agreed on 89% (49/55) and Qwen on 98% (54/55). The two raters agreed with each other on 87% (48/55) and 93% (51/55).

Agreement for each BCT and each communication style is given as counts in Appendix 3. With only five items per BCT in each set, these are shown for transparency and not as reliability estimates.

## Hallucination checks on supporting quotations

All positive consensus scores were accompanied by verbatim transcript quotations from every run that agreed on the score. These quotations made the evidence for each score traceable to the original conversation, allowing to judge whether the cited exchanges, read in context, justified the score. In future, this traceability could support human audit of individual scores.

We therefore checked every quotation the models offered as evidence for a score against the transcript (Table 5). On their first attempt, the models quoted the transcript word for word in 96.0% of cases (870/906).

The remaining 36 quotations (4.0%), spread across 31 of 80 items (10 scripts with 4 scores each, 40 per model for 2 LLMs), were not exact. Half (18) were fabricated, matching less than 90% of any line in the transcript. The other half were near-misses that pointed to the right passage but reworded it. When asked again, the models supplied a word-for-word quotation for all 31 affected items, so no final score rested on inexact evidence. Of the 69 consensus scores above zero, each one was supported by verbatim quotations from each of the runs that agreed on it.

**Table 5. Analysis of LLM-selected quote integrity from transcript.** Auditing of the text excerpts from the transcripts selected by the LLMs in the final pipeline show no scores presented by an ensemble was evidenced by quotes not found in the transcript.

| Audit | Result | Interpretation |
| --- | --- | --- |
| Verbatim quote on first offer | **96.0% (870/906)** | Models quoted the transcript exactly on the first attempt in ~96% of cases (evidence rate). |
| Non-verbatim quotes offered | **4.0% (36/906)** | 18 fabricated (<90% match to any line) + 18 near-miss (≥90%, correct passage, reworded); from 31 of 80 items. |
| Non-verbatim corrected on retry | **100% (31/31)** | Every flagged item was amended to a verbatim quote after the re-prompt; none kept a non-verbatim quote as final evidence. |
| Consensus scores resting on an unevidenced run | **0% (0/69)** | All 69 positive consensus scores had every winning temperature backed by a verbatim quote — no mixed or unevidenced scores. |

## Second-model Audit

Initial testing with second model review showed that this was optimally done when each model was audited by the other (i.e. Qwen auditing DeepSeek and vice versa). As the instructions in scoring rubric improved, however, the auditor's contribution reversed. At version 5 it raised agreement by 17 percentage points, but at versions 6 and 7 it lowered agreement by 29 and 23 points respectively. The audit step was dropped from version 8 onwards, and the final pipeline used the temperature ensemble alone. Appendix 4 describes second model auditor data in more detail.

## Further improvements in scoring rubric

To understand where the remaining disagreements came from, we compared the transcript passages the pipeline cited as evidence with those chosen by the human raters. Token and word overlap analysis showed that the pipeline was usually selecting the same passages as the raters but then giving them a different score. In other words, the models generally recognised *that* a technique had been delivered but were less consistent in judging *how well* it had been delivered.

Using iterative feedback from the human codes in the team, we therefore revised the scoring instructions over successive versions. The revisions added guidance for borderline cases and clarified the boundaries between neighbouring scores. For example, two BCTs, Consider Pros and Cons’ and ‘Goal strategizing’ were amended to a four-point scale, expanded from a two-point scale, which enabled separation of cases in which there was partial exploration of the BCT (score 1, e.g. pros but not cons discussed) from cases where there was exploration of the BCT but it was sub-optimally delivered (score 2, e.g. pros and cons discussed but not satisfactorily). Agreement for the DeepSeek ensemble rose from 68% at version 5 to 79% at versions 6 and 7, and reached 95% at version 9.

## Balancing accuracy against human review workload

In routine use, the pipeline could accept a score whenever a majority of runs agreed, or only when all runs agreed (unanimity). Requiring unanimity, the stricter rule, generally improved agreement with the human coders, but sent more items to human review (see Appendix 6a for detail).

For BCT delivery, the gain was modest. Agreement rose by 4–11 percentage points in three of the four model and transcript-set combinations, and fell by 2 points for DeepSeek on the development set. For DeepSeek, unanimity raised the share of items flagged for review from 5% to 35%, six extra items in each set. Qwen’s runs agreed with each other more often, so the stricter rule flagged only one or two extra items.

For communication styles, Qwen’s runs were unanimous on every item, so the rule made no difference. For DeepSeek, unanimity raised agreement by 4 points on the development set (to 100%) and by 1 point on the held-out set, at the cost of 12 and 3 extra reviews respectively.

Across all combinations, the unanimity rule sent 30 additional items for review, of which 8 had been scored incorrectly under the majority rule: roughly one error found for every four extra reviews. The yield varied widely. None of DeepSeek’s six extra BCT delivery reviews on the development set found an error, and only 2 of its 12 extra communication-style reviews did. Yields for Qwen were higher (0.50–1.00 errors per extra review), but rested on only one or two items each (see Appendix 6b for detail)

The choice between the two rules is therefore a trade-off. Accepting majority agreement keeps human workload to a minimum, at the cost of slightly lower accuracy. Requiring unanimity gives a modest gain in accuracy, but much of the extra review effort goes on items that were already scored correctly. The appropriate threshold will depend on how the pipeline is used: unanimity may suit settings where an incorrect fidelity score carries real consequences, while majority agreement may suit large-scale routine monitoring.

## Stakeholder Perspectives

The professional discussion group consisted of eight participants from six different UK academic research institutes and one participant from a commercial company. All participants had a background in Health Psychology but expertise ranged from PhD students and junior research assistants through to senior lecturers and a senior commercial health psychology lead. Expertise in fidelity coding varied from no experience to having led fidelity assessment on multiple complex interventions. No individuals had experience of using AI to support fidelity assessment.

The two PPIE groups comprised 28 individuals. Although demographics were not collected diversity in terms of age, ethnicity and gender was apparent.

There were four main areas of conversation which occurred across groups, although the emphasis put on each theme varied by group.

i) Cautious Optimism - All groups could see potential to the approach and reported benefits including improved efficiencies and consistency in assessing fidelity. Potential to improve patient outcomes was also discussed by all groups by providing greater understanding of ‘what works best’ for the patient in the PPI groups and by understanding what BCTs are linked to change by professionals.

ii) AI Conversational Limitations – All groups had concerns about whether AI would have the skills to interpret more subtle communication features such as body language, different language skills or use of humour. Both PPI groups reported that there may be particular concerns for certain populations such as those with a neurodiverse background or from different cultural backgrounds. Although this was a concern it was deemed as something that could be overcome assuming training of AI was on broad enough data, and human checking remained central.

iii) Governance Issues – data safety was raised as a concern for all groups with issues such as maintaining privacy, clarity on use and storage of data and risk management plans of considerable concern. It was considered that true transparency would be needed from the beginning and PPI should be involved in development from the start. This would be important to maintain trust. One group also mentioned that the legal implications particularly for health care professionals having sessions evaluated would need to be considered.

iv) AI as support not replacement. Humans were seen as essential to both the development of the technology but also in its ongoing use. One PPI group felt that patients should be able to view AI output and provide feedback on whether this was an accurate reflection of what they had felt in the session. Professionals felt that any new research the tool could help suggest areas for human checking.

# Discussion

## Summary of findings

The current study provides ‘proof of concept’ for using LLMs as a potentially reliable way to code fidelity to behaviour change techniques in accordance with the BCIO. This proof is for using written transcripts of sessions delivered between two individuals, one an exercise professional and one a participant.

**Developing the algorithm.** Our developed algorithm codes for four BCTs, and the communication styles used to deliver them. The models quoted the transcript verbatim on their first attempt in 96% of cases. This corresponds to the evidence-checking loop in Figure 1: in only 4% of cases, the LLM supported a score with a quotation that did not appear in the transcript. In every one of these cases, the retry prompt led the model to find a genuine verbatim quotation, so no accepted score was ultimately backed by a fabricated quotation. This gives confidence in the current algorithm, however the next step will be to see if the algorithm can be generalized to multiple BCTs and interventions targeted at different behaviours.

Rather than classifying individual utterances with a short context window, the model read the full transcript for each technique, which allowed it to assess components that developed across multiple exchanges. Every positive score had to be supported by verbatim quotations, which were automatically checked against the transcript, and repeated scoring runs were combined by majority vote. These procedures made the supporting evidence traceable and aimed to reduce scoring variability.

**Comparing with human coders.** In a blinded evaluation, the best DeepSeek model agreed with the human gold standard on 95% of BCT delivery items and 96% of communication-style items in the development set. The two human coders agreed with each other on 85% and 87%. On held-out transcripts, DeepSeek agreed on 74% and 89%, against 75% and 93% for the human coders. Only one item per set needed human review. On five held-out transcripts, agreement with the coders was in the same range as agreement between the coders, but the sample was too small and too uniform to estimate reliability. On five held-out transcripts, agreement with the coders was in the same range as agreement between the coders, but the sample was too small and too uniform to estimate reliability

Our evaluation, like most of its kind, measures agreement with human coders, so by its nature it cannot show AI performance being better than human performance: when the coders disagree on 15-25% of items, as ours did and as is typical of the literature, agreement above that level cannot be interpreted [49]. In other words, even if AI coding were closer to the intended BCT construct than human coding, comparison with imperfect human coders could not show it. This is a general problem for AI applied to tasks that rest on judgement where, unlike mathematics or code, there is no answer that can be checked independently of human judgement. Consistency, by contrast, can be shown directly, by re-running the model on the same transcripts. For validity, three steps beyond the scope of this 'proof of concept' study would help. First, a stronger reference: consensus scores from several independent coders, against which the model is tested as one more coder [49]. Second, validity beyond agreement: whether AI-derived fidelity scores predict participant outcomes as well as or better than human-derived scores, as human-rated quality of goal setting has been shown to predict quit attempts [30]. Third, traceable evidence: because every score in our pipeline cites verified lines of the transcript, a person can check each judgement. Our finding that the model usually identified the same passages as the coders but sometimes graded them differently suggests that the main remaining task is clearer grading rules, which should improve validity and reliability for coders and models alike.

## Challenges Overcome

In development of the algorithm a number of challenges were overcome including ensuring that the BCTs were linked to a specific behaviour – in this case exercise. rather than other behaviours in the transcript such as adherence to chemotherapy. This is particularly important in behaviour change interventions as frequently there is more than one behaviour targeted in an intervention, hence ensuring correct linkage between a BCT and the behaviour (or behavioural outcome) is critical. In addition, even though we only coded four BCTs we found that some were more complex to code than others (e.g. goal strategizing versus Self monitor behaviour ). This was because some BCTs have multiple components e.g. identifying problems as well as solutions, whilst others only have one component. The increasing number of BCTs in the BCIO is in part a reflection of increased attempts to simplify BCT definitions to one codable element and this is a work in progress. For the purposes of this study however the fact we were able to account for this complexity through differences in the coding system is important as it demonstrates flexibility within our algorithm.

A second challenge was ensuring that coding took into account prior contextual conversation whether this was from the exercise professional or participant. To do this reliably, the model assessed each BCT against the complete transcript in a single pass. The third challenge was the variability of LLM output, which we addressed by scoring each transcript three times and accepting a score only when a majority of runs agreed.

The final challenge was making sure the model’s judgements were grounded in what was actually said: every score above zero required a verbatim quotation, which was checked automatically, so each score can be traced to the lines of the session that justify it.

## Stakeholder and PPI contributions

When presented to stakeholders both professionals and PPI had positive attitudes. Although recognised as only a starting point all participants could see the potential of this use of AI and felt it would be beneficial. Amongst PPI there was little concern around sessions being recorded and several participants reported that they had already experienced clinicians using AI to record and summarise consultations. They did highlight however a need for strong oversight to ensure safe and ethical use of data. Professionals saw the tool as a way to flag items for human checking. This matches our design, in which uncertain items are routed to a human reviewer.

PPI questioned whether AI could interpret body language, language differences or humour, particularly for neurodivergent and culturally diverse people, but felt this could be overcome with broad validation and human checking.

## Strengths and Limitations

A strength of the current study was that it used real world data to code not only BCTs but the communication style with which they were delivered. This is more representative of live speech where how prose are delivered can influence interpretation. Going forward it will be important to consider how things such as humour, sarcasm, metaphorical speech as well as non-verbal cues are communicated. The current study used written transcriptions but with increased computing power it may be preferable to use audio recordings of sessions or even video recordings, although the latter must be balanced against the need for anonymity of participants. Although we did not specifically time the length of time it took humans relative to the AI models to 'code' transcripts it was clear that there AI had time-savings and future studies would be recommended to further quantify this.

Models were also hosted within a Trusted Research Environment, which addresses stakeholders’ governance concerns. Given current concerns about risks of AI in the general population it is imperative that research is conducted in such a secure environment as data breaches from less secure environments could irreversibly impair trust. This was indicated by our stakeholder conversations. Holding such conversations at the very start of a methodology was a further strength and was clearly appreciated by both professional and PPIE stakeholders.

There were also some limitations to our study. We used only a small amount of data transcripts and small number of BCTs. There was also some misbalance between development transcripts and held out transcripts in length. This was less problematic as this was only a proof of concept study, however future studies will need to be conducted with larger, and diverse datasets and also with higher number of human coders. Similarly, it is possible that those transcripts selected were not representative of the STAMINA population as a whole, albeit they were selected at random. All recipients had English as their first language and had white British ethnicity. Moving forward it is important that LLMs are trained on data from as broad a demographic as possible including different genders, ages, cultures to ensure inequities aren’t propagated and coding is fair, inclusive and free from bias [50].

When testing reliability we compared two models with human raters, one with majority score over multiple runs and one with unanimity. Both performed at a level comparable to agreement between the two trained human raters, including on held-out transcripts they had not been developed on. This comparison should be read with some care. A model's score counted as agreeing if it matched *either* rater, whereas the two raters could only agree with each other, which gave the models a built-in advantage. The number of BCT delivery items is also small, so a difference of one or two items produces a large change in percentage. The switch in which model performed better between the development and held-out sets is likely to reflect this.

Finally, our models were not trained on STAMINA data i.e.no parameters were updated using this dataset, and all improvements came from prompt engineering rather than model training. During development, most disagreements between the model and human raters arose from how the rating scale itself was applied rather than from the model misunderstanding the transcripts, so the wording and structure of the prompt had a greater effect on performance than any change to the model would have. For future reliable fidelity assessment it is important that both BCTs which are present and intended and those present but unintended are coded accurately.

## Recommendations for future practice

*Clear and explicit governance.* LLM-based fidelity assessment needs clear governance. Organisations should be transparent about how session data are stored, accessed and used, host models in secure environments, and consider the legal implications for practitioners whose sessions are evaluated. Involving patients from the start of development will help maintain trust.

*Validation studies.* Larger validation studies are needed, with more diverse samples, to test performance across coaches, services and target behaviours. Because LLMs and scoring rubrics change, validation against trained human coders should be repeated whenever feasible.

*Menu-based systems.* A menu-based system within ‘designed for purpose’ software would let users choose the BCTs, behaviours and communication styles relevant to their own intervention. This would make the approach usable across different programmes without redesigning the instructions given to the model.

*Next Steps.* Accurate fidelity assessment requires coding not only the BCTs specified in an intervention protocol but also those delivered without being planned, so that assessment reflects what actually happened in a session. Written transcripts also miss non-verbal cues such as tone, pauses and body language, which can change how a technique is received. Future systems must be culturally responsive, recognising that communication styles and expectations differ between populations. Above all, LLM-based coding must be fair, inclusive and free from bias. This can only be demonstrated through validation in diverse populations, with continued human oversight.

## Ethics statement

The study involved retrospective analysis of a data corpus collected from a lifestyle behaviour change intervention [STAMINA NIHR RP-PG-1016-20007 [31]. Ethical approval for the original collection of data was provided by West of Scotland Research Ethics Committee (120/WS/0069) and included informed consent for data to be used in fidelity assessments. Chief investigator and sponsor approval for this extended use of data was obtained. Further ethical approval for the proposed specific use of the data was acquired from Queen Mary University of London ethics board (QME25.1756). All data was held securely within UCL's ARC Trusted Research Environment. The Artificial Intelligence (including LLMs) hosted in this environment was run locally and did not use any external application profiling interface (API). Stakeholder and PPI contributors took part in an advisory role and consented to recording. PPI contributors received a £30 voucher.

## Acknowledgements

We thank Professor Susan Michie, Professor Fabiana Lorencatto, Professor Stephanie Taylor and our PPI representatives for their support and guidance in steering the project.

## Funding Statement

The research was funded by the National Institute for Health and Care Research (NIHR) Research Support Service (RSS) Methodology Research Fund.

## Author contributions statement

FJ, JI and LS conceived the approach and experiments, and wrote the paper. FJ prepared the datasets, processed the datasets, wrote the code, conducted the experiments and analysed the results. CM and LS annotated and analysed the data
All reviewed the research and the manuscript. All authors approved the manuscript.

## Data availability statement

The transcripts contain sensitive conversations between patients and exercise professionals and cannot be shared publicly.

## Code availability statement

The pipeline code and scoring prompts (Appendix 7, version 9) are available at https://github.com/jozsaf/BCT_FIT.git. DeepSeek-R1-Distill-Llama-8B and Qwen2-7B-Instruct are openly available from Hugging Face.